\documentclass[final,5p,times,twocolumn]{elsarticle}

\usepackage{amssymb}
\usepackage{amsmath}
\usepackage{multirow}
\usepackage{enumerate}
\usepackage{booktabs}
\usepackage{makecell}
\usepackage{xcolor} 
\usepackage{url} 
\usepackage[ruled,linesnumbered]{algorithm2e}

\usepackage[flushleft]{threeparttable}
\usepackage[figuresright]{rotating}

\begin{document}

\begin{frontmatter}

\title{Efficient Fault Detection for Freight Train Images via Training-free Neural Architecture Search} 

\author[1,2,3]{Mingying~Li}

\author[1,3]{Pengkun~Zou}

\author[1,3,4]{Jinyu~Liu}

\author[4]{Ruoyi~Hao}

\author[4]{Hongliang Ren}

\author[1,2,3,5,6]{Yang~Zhang}

\affiliation[1]{organization={School of Mechanical Engineering},
            addressline={Hubei University of Technology}, 
            city={Wuhan},
            postcode={430068}, 
            country={China}}
\affiliation[2]{organization={Key Laboratory of Symbolic Computation and Knowledge Engineering of Ministry of Education},
            addressline={Jilin University}, 
            city={Jilin},
            postcode={130012}, 
            country={China}}
\affiliation[3]{organization={Hubei Key Laboratory of Modern Manufacturing Quality Engineering},
            addressline={Hubei University of Technology}, 
            city={Wuhan},
            postcode={430068}, 
            country={China}}
\affiliation[4]{organization={Department of Electronic Engineering},
		  addressline={The Chinese University of Hong Kong}, 
			city={Hong Kong},
			postcode={}, 
			country={China}}
\affiliation[5]{organization={National Key Laboratory for Novel Software Technology},
			addressline={Nanjing University}, 
			city={Nanjing},
			postcode={210023}, 
			country={China}}
\affiliation[6]{organization={Vehicle Measurement, Control and Safety Key Laboratory of Sichuan Province},
			addressline={Xihua University}, 
			city={Chengdu},
			postcode={610039}, 
			country={China}}
            
\cortext[1]{Corresponding author: Yang~Zhang} 

\begin{abstract}
Freight train safety relies on visual fault detection systems that need real-time performance under resource constraints. Deep neural networks have shown promising results in freight-train fault detection, but manually designing effective architectures often requires substantial expert effort. Neural architecture search (NAS) automates architecture design within a predefined search space. Training-free NAS evaluates candidate architectures using proxy indicators without repeatedly training each candidate. However, the ability of individual zero-cost proxies to reflect downstream detection performance may vary across architectures and tasks. In this paper, we propose a training-free framework that discovers specialized detection backbones for railway inspections. Specifically, we integrate three training-free indicators to assess trainability, expressivity, and computational complexity. To combine proxy evaluations with different numerical scales and preferences, we employ nonlinear rank-based aggregation to guide candidate selection under architectural resource constraints. Moreover, we design a domain-informed block-wise search space to explore backbone configurations for railway components at different scales. Experiments on freight-train fault detection datasets show that TEC-NAS achieves competitive detection accuracy with compact backbones compared with representative hand-crafted and NAS-based methods, obtaining 58.8\% and 60.4\% mAP on the Bottom View and Side View datasets, respectively. To facilitate reproducibility, the source code, freight-train datasets, and trained model weights are publicly available at \url{https://github.com/MVME-HBUT/TEC-NAS}.

\end{abstract}


\end{frontmatter}



\section{Introduction}
\label{sec:introduction}
Freight train fault detection demands highly efficient and robust visual inspection capabilities to ensure operational safety under strict resource constraints. While deep learning methods have shown potential in this domain~\cite{RFDNet,zhang2024efficient}, designing effective neural networks remains challenging due to the reliance on expert knowledge and the computational burden of iterative training.
In contrast to human-designed methods, neural architecture search (NAS) automates the process of architecture engineering within specified computational budgets.
The main pipeline of NAS consists of the search space, search strategy, and performance evaluation. The search space defines the design principles of architecture, while the search strategy determines how to explore potential architectures within the search space. The search strategy involves evolutionary algorithms~\cite{DetNAS, 2021OPANAS, NGSLSO}, reinforcement learning~\cite{NAS-FPN, NAS-FCOS, VDS}, and gradient-based methods~\cite{Auto-FPN, FAD, TSAN++}. Upon completion of the search process, the performance of the selected model is evaluated. The straightforward approach is to fully train and evaluate candidate architectures on the validation set. However, this is computationally prohibitive, often consuming hundreds of GPU-days for industrial-scale datasets~\cite{zhang2024efficient}.

\begin{figure}[!t]
	\centering	\includegraphics[width=3.3in]{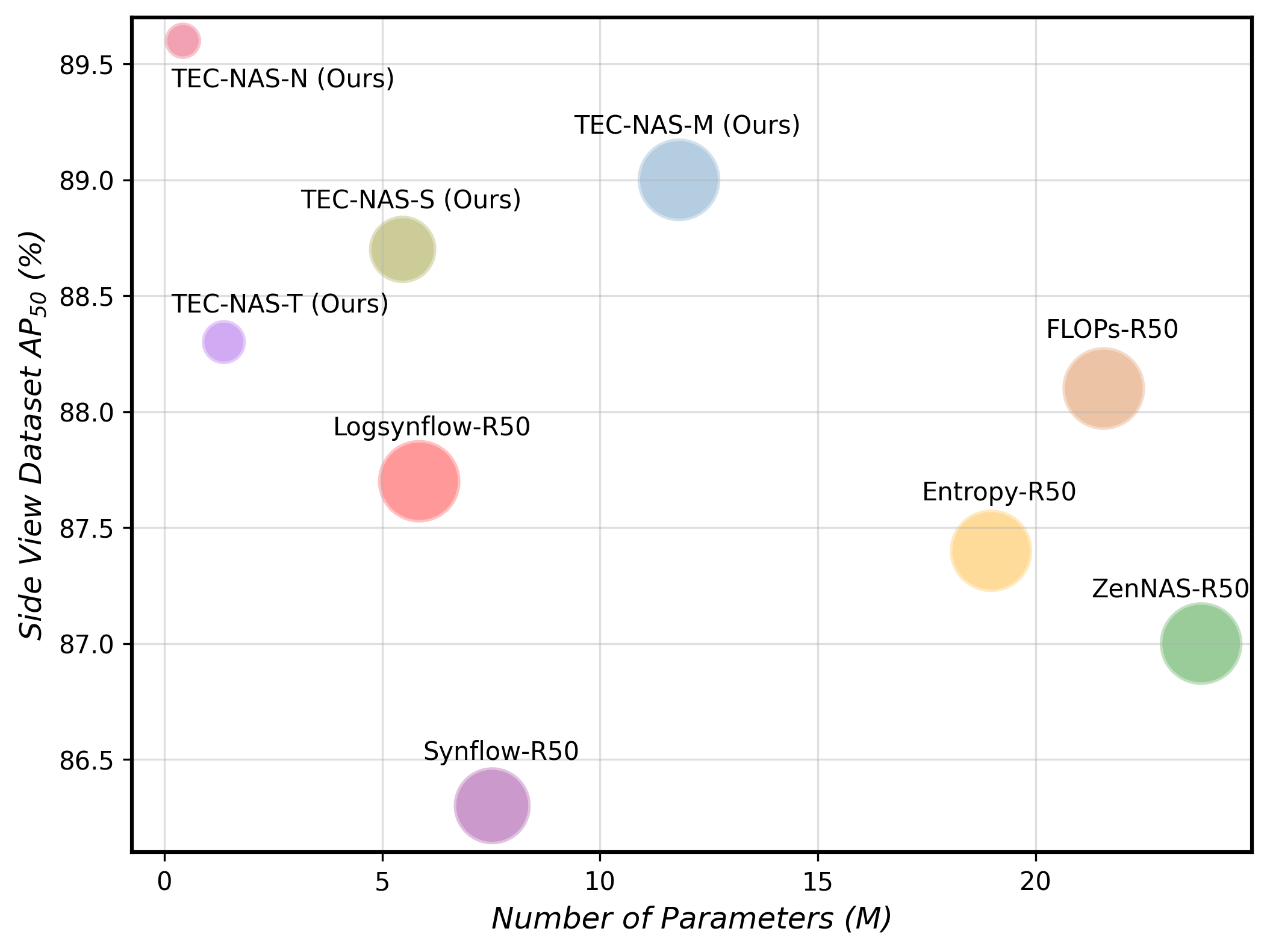}
        \caption{Comparison of training-free NAS methods under a unified evolutionary search strategy on the Side View dataset for freight train images. The circle size represents the FLOPs of the model, with larger circles indicating higher FLOPs. By combining training-free metrics from trainability, expressivity, and complexity within the same evolutionary framework, TEC-NAS achieves comprehensive performance on the ResNet-50 search space while demonstrating effectiveness on other search spaces.}
	\label{bubble}
\end{figure}

Recently, training-free NAS approaches have been introduced to overcome the high computational cost during the search process. Instead of relying on repeated candidate training, these methods estimate architectural properties through proxy functions. While earlier frameworks often evaluated particular properties, such as expressivity~\cite{NASWOT} or trainability~\cite{Logsynflow}, these properties describe different but potentially interrelated aspects of neural architectures, and their relationship may depend on the architecture and evaluation setting. Although existing zero-cost proxies have shown promise in standard NAS benchmarks, their ranking reliability may vary across search spaces and downstream tasks~\cite{aznas}. Therefore, rather than assuming that existing proxies are ineffective in specialized industrial applications, we investigate the complementary use of architectural indicators for freight-train fault detection. Moreover, increasing network depth or parameter count does not necessarily guarantee improved representation quality or accuracy. For freight-train images containing subtle defects and components at different scales, these considerations motivate the joint evaluation of trainability, expressivity, and computational complexity when selecting candidate backbones.

The motivation of our work arises from the need to evaluate multiple architectural properties when searching for efficient detectors for freight-train images. Different zero-cost proxies may assign different preferences to candidate architectures, making their joint use a practical consideration. Multi-objective NAS methods address such trade-offs through approaches including scalarization and Pareto-based optimization~\cite{MONAS,NSGA}. Direct weighted aggregation of unnormalized objectives may require careful treatment of metric scales and weighting coefficients. In contrast, Pareto dominance compares objectives without summing their numerical magnitudes, although selecting a single architecture from non-dominated candidates may require an additional decision criterion. Motivated by these considerations, TEC-NAS adopts rank-based aggregation to combine heterogeneous proxy evaluations into a unified candidate-ranking score within a constrained evolutionary search framework for freight-train fault detection.

In this paper, we present a unified training-free NAS framework tailored to the practical requirements of freight train fault detection. The framework employs evolutionary search to identify detection backbones by jointly considering multiple intrinsic architectural properties. Unlike general visual recognition tasks, freight train inspection requires architectures that simultaneously provide sufficient representational capacity for detecting subtle structural anomalies, stable trainability under highly imbalanced industrial data, and low computational complexity for practical deployment. To coordinate these heterogeneous properties without costly candidate training, we employ a rank-based nonlinear aggregation mechanism that alleviates scale inconsistency among zero-cost proxies and favors architectures with consistently competitive rankings across multiple indicators. The proposed TEC-NAS focuses on incorporating multi-property training-free evaluation into constrained industrial object detection and integrating it within a task-specific evolutionary search approach. Moreover, to accommodate railway components ranging from large structural parts to small bolts and fasteners, we design a domain-specific block-wise search space that jointly explores channel widths, network depths, and kernel configurations, thereby balancing architectural flexibility and search efficiency. By integrating training-free indicators of expressivity, trainability, and computational complexity, the proposed framework identifies effective architectures within a ResNet-50-like search space, as illustrated in Fig.~\ref{bubble}. The methodology of TEC-NAS is distinguished by its holistic approach, incorporating diverse architectural evaluation, limited evolutionary search, and a focused block-wise exploration of the search space, rather than relying on a single proxy or aggregation method. Extensive experiments across different search spaces, detectors, trackside viewing conditions, and the MS COCO dataset demonstrate that TEC-NAS achieves competitive detection accuracy with low search overhead. The resulting architectures obtain 58.8\% mAP on the Bottom View dataset and 60.4\% mAP on the Side View dataset, demonstrating the effectiveness and transferability of the proposed framework for freight train fault detection.

We summarize the key contributions of this work as follows:
\begin{itemize}
    \item We design a task-oriented training-free NAS framework for freight-train fault detection that jointly evaluates candidate architectures in terms of trainability, expressivity, and computational complexity under practical deployment constraints.

    \item We adopt a nonlinear rank-based aggregation strategy to coordinate conflicting zero-cost proxies and integrate it into the architecture search process, enabling the identification of architectures with balanced proxy rankings and strong downstream detection performance.

    \item We construct a domain-specific block-wise search space that jointly explores network depth, channel width, and kernel configuration to adapt the receptive field and feature representation to multi-scale railway component faults.

    \item We provide extensive empirical evidence that NAS-optimized architectures achieve a favorable accuracy–efficiency trade-off compared with conventional manually designed models, while also demonstrating effectiveness across different detectors, viewing conditions, search settings, and the MS COCO dataset.
\end{itemize}

The rest of this paper is organized as follows. We review related work in Section~\ref{sec: related_works}. In Section~\ref{sec:preliminary}, we introduce the preliminaries. Section~\ref{sec:proposed method} describes the details of the proposed framework. The experimental datasets, details, results, and discussion are presented in Section~\ref{sec:experiments}. Finally, Section~\ref{sec:conclusion} concludes the work and plans for the future. To support reproducible research and facilitate further investigations, we publicly release the TEC-NAS implementation, the freight-train datasets used in our experiments, and the trained model weights at \url{https://github.com/MVME-HBUT/TEC-NAS}.

\section{Related works}\label{sec: related_works}
\subsection{Fault Detection for Freight Train Images}
As deep learning develops, there has been considerable research on visual fault detection in freight trains based on convolutional neural networks (CNNs). For example, Ren \textit{et al.}~\cite{2.A.2} proposed a new domain adaptation model with a novel weighting strategy and a parallel channel attention module to achieve open-set detection of train bearings with noise interference. Zhang \textit{et al.}~\cite{2.A.3} proposed a lightweight train image fault detection network based on YOLOX~\cite{YOLOX} to improve the detection accuracy and speed tailored for resource-limited edge deployment environments. Qiu \textit{et al.}~\cite{2.A.4} proposed a suppression of spatial activation for unsupervised anomaly detectors to eliminate false positives in fault detection in freight train images. Zhang \textit{et al.}~\cite{2.A.5} proposed an improved matrix network and a lightweight backbone to detect multiscale key components of the train braking system. Zhang et al.~\cite{2.A.6} proposed a heterogeneous self-distillation framework that ensures detection accuracy and speed while meeting low-resource requirements, significantly enhancing the precision and efficiency of visual fault detection in freight trains. Despite these advances, most existing methods rely on manually designed backbones, which requires tedious trial-and-error to adapt to the diverse scales of railway components. Furthermore, railway inspection images are often captured in challenging environments. Recent studies have explored image restoration and enhancement, such as nighttime haze removal~\cite{UVRM, NightHazeFormer} and color priors~\cite{IHDCP}, to improve visual quality. More recent restoration approaches provide additional insights into recovering structural and texture information from degraded observations. ECRformer~\cite{ECRformer} employs an efficient Transformer-based restoration framework, while Zhang \textit{et al.}~\cite{MS2TAN} proposed to exploit multi-scale spatial-temporal attention for image reconstruction. VNDHR~\cite{VNDHR} investigates degradation-aware restoration, and fractional-order variational model (FOVM)~\cite{FOVM} introduces focal modulation for recovering image details under complex degradation conditions. Although some of these methods were originally developed for remote-sensing or general image-restoration tasks, their restoration mechanisms may provide complementary preprocessing solutions for freight-train images affected by motion blur, low illumination, adverse weather, and sensor noise. Image restoration and TEC-NAS address complementary aspects of robust railway inspection: restoration methods improve the quality of degraded inputs, whereas TEC-NAS searches for compact and effective detection backbones under explicit deployment constraints. The joint optimization of image restoration and architecture-searched fault detection remains a promising direction for future research. However, searching for architectures that are inherently robust to industrial noise is also essential and remains an open challenge.

\subsection{General Object Detection}
Existing object detectors can be broadly classified into two categories: one-stage and two-stage detectors. Two-stage detectors, such as Faster region CNN (R-CNN)~\cite{Faster_R-CNN}, Libra R-CNN~\cite{Libra_R-CNN}, Sparse R-CNN~\cite{Sparse_R-CNN}, and Cascade R-CNN~\cite{Cascade_R-CNN}, first generate region of interest (RoI) proposals using a region proposal network (RPN) and then refine the final results. While these methods achieve good performance, they are computationally intensive due to the RPN. On the other hand, one-stage detectors, including fully convolutional one-stage (FCOS)~\cite{FCOS}, generalized focal loss (GFL)~\cite{GFL}, RetinaNet~\cite{Retinanet}, and VarifocalNet~\cite{VarifocalNet}, directly predict the bounding boxes and their corresponding categories without using RPN, making them suitable for efficient inference on edge devices, though at the expense of some performance. Moreover, transformers~\cite{DETR,Deformable_DETR,LUO2025111128} have emerged as a recent advancement in deep learning. For instance, Deformable DETR~\cite{Deformable_DETR} overcomes the challenges of slow convergence and limited performance in detecting small objects. Compared to traditional detection pipelines, transformer-based detectors eliminate the need for prior anchors and non-maximum suppression.

\subsection{Neural Architecture Search for Object Detection}
Neural architecture search automates the design of neural networks. Recently, there has been an increasing focus on NAS for object detection. These methods can be broadly classified into three streams based on different search strategies: evolutionary algorithms, reinforcement learning, and gradient-based methods. However, some approaches combine more than one strategy. For example, DetNAS~\cite{DetNAS} employs evolutionary search, while OPANAS~\cite{2021OPANAS} combines one-shot supernet training with evolutionary selection. The reinforcement learning-based methods~\cite{NAS-FPN,NAS-FCOS} use learned search policies to explore detection-specific architectures, including feature pyramids and prediction heads. The gradient-based methods~\cite{Auto-FPN} relax the discrete search space to enable direct gradient-based optimization of architectures. The computational cost of these approaches depends on the candidate evaluation procedure, search strategy, and computational budget. Methods involving repeated candidate training may require considerable resources, while weight-sharing and differentiable approaches can reduce parts of the evaluation cost. These methods may optimize different detector components, including backbones, feature pyramids, and prediction heads. To further improve search efficiency beyond full training, weight-sharing or one-shot NAS methods have been proposed. For instance, SPOS~\cite{SPOS} and FairNAS~\cite{FairNAS} train a single supernet to rank candidate architectures. By sharing trained weights among candidates, these methods avoid training every candidate independently, although training the supernet still incurs computational cost. Training-free evaluation offers another way to reduce candidate evaluation overhead without requiring supernet training during architecture search. Recent studies have also considered detection accuracy, computational efficiency, and deployment constraints in architecture design. For example, YOLO-NAS~\cite{yolonas} uses neural architecture search to explore accuracy--latency trade-offs, including quantization-oriented design considerations. PIS-NAS~\cite{pisnas} and TPC-NAS~\cite{tpcnas} represent additional NAS-based approaches, with TPC-NAS using a total-path-count score for training-free architecture evaluation. These studies demonstrate the range of available architecture search and evaluation strategies. Building on this research, TEC-NAS focuses on freight-train fault detection by combining a domain knowledge-guided block-wise search space with training-free indicators of trainability, expressivity, and computational complexity. It uses rank-based aggregation to guide candidate selection under architectural resource constraints. The effectiveness of this design is examined through the comparative search and downstream detection experiments, rather than assumed from general limitations of existing NAS methods.

\subsection{Training-Free NAS}
Training-free NAS evaluates candidate architectures using zero-cost proxies instead of full network training, thereby substantially reducing the computational cost of architecture evaluation. Early studies mainly assessed individual architectural properties. For example, SynFlow~\cite{Synflow} and LogSynFlow~\cite{Logsynflow} characterize trainability through gradient-flow-related statistics, whereas NASWOT~\cite{NASWOT} and Zen-NAS~\cite{Zennas} estimate representational expressivity using activation patterns, feature distributions, or task-oriented structural responses. Subsequent methods extended zero-cost evaluation toward generalization-related properties. ZiCo~\cite{zico} evaluates gradient consistency, while MeCo~\cite{meco} measures feature-map correlation. More recent studies further improve the discrimination, reliability, and efficiency of zero-cost proxies. ePADS~\cite{epads} introduces a perturbation-aware distinguishing score to improve architecture discrimination, WRCor~\cite{wrcor} evaluates expressivity and generalizability through weighted correlations between network responses to different input samples, FMeCo-SWOT~\cite{FMeCo-SWOT} reduces the computational redundancy of MeCo by focusing on activation features and combines feature correlation with input-discrimination capability in a unified gradient-free proxy, and InTrain~\cite{InTrain} characterizes intrinsic trainability through the joint modeling of geometric capacity and optimization resilience. Beyond individual proxies, TE-NAS~\cite{Tenas} and AZ-NAS~\cite{aznas} explore the joint use of complementary zero-cost indicators and rank-based aggregation for architecture evaluation. These advances demonstrate a clear transition from isolated heuristic indicators toward more stable, efficient, and multidimensional assessments of architectural quality. Nevertheless, coordinating heterogeneous indicators remains challenging because different proxies may exhibit inconsistent scales, conflicting preferences, and varying reliability across search spaces and tasks. In industrial fault detection, an architecture with strong theoretical expressivity may still suffer from poor trainability or excessive computational complexity. Different from prior general-purpose classification-oriented approaches, TEC-NAS integrates rank-based multi-property evaluation with a domain-specific block-wise search space, explicit parameter and FLOP constraints, and evolutionary search for freight-train fault detection.

Multi-objective NAS has been investigated using scalarized objectives, Pareto-based evolutionary algorithms, and local search strategies. For example, scalarized reward design can incorporate multiple performance and resource considerations~\cite{MONAS}, while NSGA-II employs non-dominated sorting and diversity preservation to maintain competing solutions~\cite{NSGA}. Scalarization may require suitable normalization and weight selection when the objectives have different numerical scales. Pareto-based optimization avoids directly aggregating raw objective values, but may yield multiple non-dominated architectures that require further selection according to application requirements. TEC-NAS follows a different practical formulation by converting Entropy, LogSynFlow, and FLOPs into relative rankings and aggregating them into a single criterion for candidate selection under resource constraints. Its effectiveness is evaluated empirically rather than inferred from a presumed limitation of Pareto sorting.

\section{Preliminary}
\label{sec:preliminary}
In the task of  fault detection for railway train image, achieving real-time and accurate identification of defects in complex components is a critical and challenging objective. This challenge necessitates an efficient balance among model training stability, feature representation capability, and computational complexity. Therefore, trainability, expressivity, and complexity are three important properties to characterize networks. A network can obtain high performance only if it possesses these properties. Research focused on these properties is key to building robust and efficient fault detection systems.

\subsection{Trainability in Deep Neural Network}
The trainability of a neural network reflects how quickly and effectively it converges to a desirable performance of visual fault detection. Synflow~\cite{Synflow} utilized gradient to measure parameter importance in the pruning field, and then it extended this concept as a proxy score to evaluate the trainability of networks in NAS. It computes a loss function, which is simply the Hadamard product of all parameters in the neural network, as follows: 
\begin{equation}\label{equ3}
Synflow = \sum_{i=1}^N  |\frac{\partial L}{\partial \theta_i} \odot \theta_i|.
\end{equation}
However, SynFlow may suffer from gradient explosion. Following~\cite{Logsynflow}, we use logarithms to mitigate this issue and define it as the trainability score $s^T$, which is given by
\begin{equation}\label{equ4}
s^T = Logsynflow = \sum_{i=1}^N  |log \frac{\partial L}{\partial \theta_i} \cdot \theta_i|.
\end{equation}

\subsection{Expressivity in Deep Neural Network}
The expressivity of a neural network indicates how well the patterns it captures and represents in fault data of freight train images. From the perspective of information theory, deep neural networks can be modeled as information systems, where their expressivity is determined by the differential entropy. Suppose the input follows the Gaussian distribution, the differential entropy $H$ can be defined as follows~\cite{information}: 

\begin{equation}\label{equ1}
H = \frac{1}{2}log(2\pi)+\frac{1}{2}+log(\sigma).
\end{equation}
The differential entropy only correlates with the variance. Based on this observation, MAE-DET~\cite{Maedet} measures the expressivity of architectures by computing the variance within feature maps. Suppose a $L$ layer network $F$ initialized with a standard Gaussian distribution $\mathcal{N}(0,1)$. We define the expressivity score $s^E$ using the differential entropy of the network as follows:
\begin{equation}\label{equ2}
s^E = H(F) = \sum_{l=1}^LH(l).
\end{equation}

\subsection{Complexity in Deep Neural Network}
The complexity of a neural network reflects its ability to generalize robustly across diverse data and adapt to structural changes to some degree. Moreover, the complexity of visual fault detection framework directly impacts deployment efficiency on hardware platforms, including floating-point operations (FLOPs)~\cite{flops}, memory footprint, and the number of Params. On these grounds, we employ FLOPs as a complexity score $s^C$ to search for networks within a predefined computational budget.

\begin{figure*}[!t]
\centering
    \includegraphics[width=6.2in]{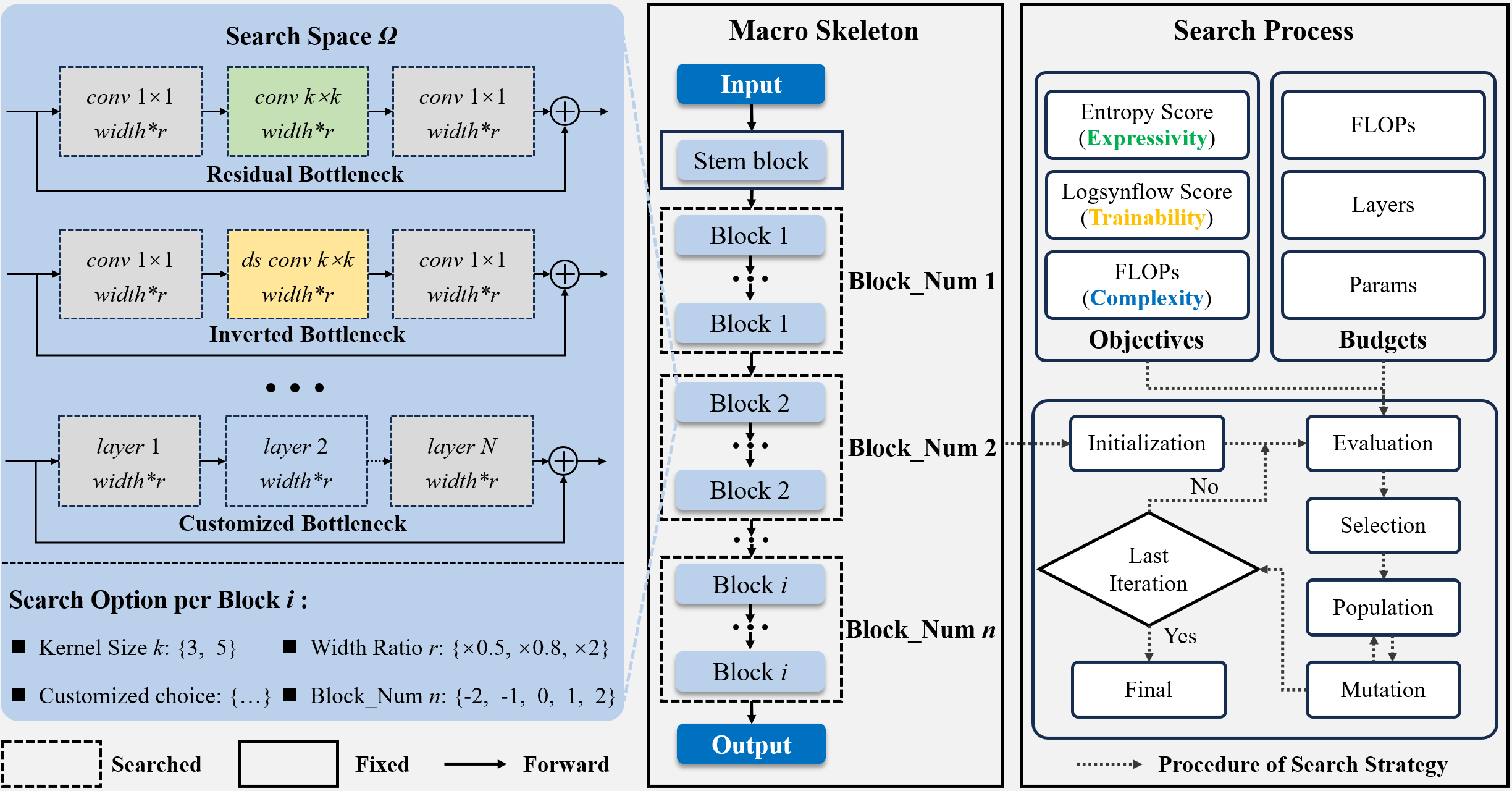}
    \caption{The overall framework for visual fault detection of railway trains. The macro skeleton defines the backbone architecture. The domain knowledge-guided block search space contains mainstream and customized bottlenecks. For each searched block, we search for the kernel size $k$, block number $n$, and width ratio $r$. The search process is carried out by an evolutionary algorithm, which involves some main steps: initializing the architecture, evaluating the architecture's performance by predefined objectives under given computational budgets, generating new candidates by mutation, and looping the steps until the last iteration.} 
	\label{Framework}
\end{figure*}

\section{Proposed Method}
\label{sec:proposed method}
In this section, we first introduce the overall knowledge-informed framework of visual fault detection for railway trains. Then, we detail the design of the search space, and a non-linear ranking aggregation is proposed to combine training-free proxies. Finally, we present the search algorithm for visual fault detection.

\subsection{Overall Framework}
The overview of our framework is presented in Fig.~\ref{Framework}, which aims to optimize detectors for efficient fault detection of freight train images. The macro skeleton defines the backbone architecture, in which the domain knowledge-guided block-wise search space is designed to flexibly adjust the architectural parameters to accommodate different computational constraints. In addition, the block type in the search space can be customized to meet the specific requirements of different domains. The main pipeline of the search process involves initialization, evaluation, selection, and mutation. During the evaluation, we utilize LogSynFlow~\cite{Logsynflow}, Entropy~\cite{Maedet}, and FLOPs~\cite{flops} training-free proxies to assess the characteristics of neural networks from trainability, expressivity, and complexity, respectively. To address the magnitude difference between different training-free proxies, we use rankings of each metric in its corresponding population instead of scores. Moreover, we employ a nonlinear ($NL$) aggregation strategy informed by prior knowledge of freight train images to combine proxy rankings and guide the selection of architectures with favorable overall evaluations. For a candidate network $F$, let $L(F)$, $\operatorname{FLOPs}(F)$, and $\operatorname{Params}(F)$ denote its number of layers, floating-point operations, and parameters, respectively. Let $L_{\max}$, $B_{\mathrm{FLOPs}}$, and $B_{\mathrm{Params}}$ denote the corresponding architectural resource limits. The architecture selection objective is formulated as follows:

\begin{equation}\label{equ5}
\begin{aligned}
\underset{F}{\operatorname{Maximize}}\quad
& NL\!\left\{
\sum_{p\in\{T,E,C\}}
\operatorname{Rank}\!\left(s^p(F)\right)
\right\},\\
\text{subject to}\quad
& L(F)\le L_{\max},\\
& \operatorname{FLOPs}(F)\le B_{\mathrm{FLOPs}},\\
& \operatorname{Params}(F)\le B_{\mathrm{Params}}.
\end{aligned}
\end{equation}

\subsection{Search Space}
To flexibly determine the architectural parameters~\cite{zhang2024efficient}, we present a block-wise search space influenced by domain knowledge to develop an efficient backbone architecture $F = \{B_1, ..., B_i, ... \}$. The primary decision components governing our search space design include the kernel size $k$, width ratio $r$, and the number of blocks $n$ within each stage. Accordingly, the total search space size is mathematically defined by the combinatorial possibilities of all candidate choices for these parameters ($k, r, n$) across the sequential backbone topology. In this design, both block type and specific search options within each block can be customized to suit different domains (tasks). For example, mainstream bottlenecks, including residual blocks~\cite{resnet-50} and MobileNet blocks~\cite{2018MobileNetV2}, or customized bottlenecks can be incorporated to handle the requirements of different scenarios. Moreover, we design our efficient backbones in the manner of a vanilla CNN following~\cite{Zennas, Maedet}. The vanilla network, a widely used detection backbone, consists mainly of multiple convolutional layers followed by ReLU activations. To better confirm that the performance gains are attributed to the design of the backbone while maintaining simplicity, we remove auxiliary components like the squeeze-and-excitation (SE) block, self-attention block, batch normalization (BN), and residual link during the search process. Such auxiliary structures like SE and self-attention block have less impact on the expressivity of networks, while BN and residual link will interfere with the trainability of networks~\cite{Zennas}. During the training process, these components can be easily added to the searched backbone to improve performance. The search space is rigidly restricted by its respective constraints defined by the predefined computational budgets ($\textit{Budgets}\{\text{Layers}, \text{FLOPs}, \text{Params}\}$), which ensures that any generated valid architecture candidate strictly conforms to the resource limitations specified in Eq.~\eqref{equ5}.

\subsection{Rank-Based Nonlinear Aggregation}
The raw values of different training-free proxies may vary substantially in scale and distribution, making direct numerical aggregation unreliable. We therefore transform each proxy score into its relative rank within the current population before aggregation. Following the general principle of rank-based multi-proxy evaluation adopted in prior training-free NAS studies, the aggregation mechanism is used here as a component of the overall task-specific search framework rather than claimed as a fundamentally new mathematical operator. Specifically, we denote the considered architectural properties as $M\in\{E,T,C\}$, corresponding to expressivity, trainability, and computational complexity, respectively. For a population containing $k$ candidate architectures, the proxy scores associated with property $M$ are represented as $S^M=[s^M(1),\ldots,s^M(k)]$. The ranking direction of each proxy is adjusted so that a larger rank consistently denotes a more desirable architecture. The aggregated score of the $i$th architecture is defined as
\begin{equation}\label{equ6}
s^{agg}(i)=\sum_{M\in\{E,T,C\}}
\log\left(\frac{\operatorname{Rank}(s^M(i))}{k}\right),
\end{equation}
where $\operatorname{Rank}(s^M(i))\in\{1,\ldots,k\}$ denotes the relative rank of the $i$-th architecture under proxy $M$. For expressivity and trainability, larger proxy values receive higher ranks, whereas the ranking direction is reversed for computational complexity so that architectures with lower complexity receive higher ranks.

Equation~\eqref{equ6} expresses the aggregated score as the logarithm of the product of normalized ranks. This formulation favors candidates with relatively favorable rankings across the considered properties, while a low rank in any one property reduces the aggregated score. Compared with directly combining raw proxy values, rank transformation reduces dependence on their numerical scales and units. Nevertheless, the ranks themselves may vary with initialization and other evaluation conditions; therefore, the aggregation does not eliminate stochastic variability or guarantee an optimal trade-off among architectural properties. In TEC-NAS, this aggregation mechanism is integrated with the domain-specific block-wise search space, explicit parameter and FLOP constraints, and evolutionary architecture exploration. Its contribution lies in coordinating heterogeneous zero-cost indicators for backbone search, while the effectiveness of the complete framework is ultimately evaluated through downstream detection performance.

\subsection{Search Algorithm}
\begin{figure}[!t]
	\centering	\includegraphics[width=3.3in]{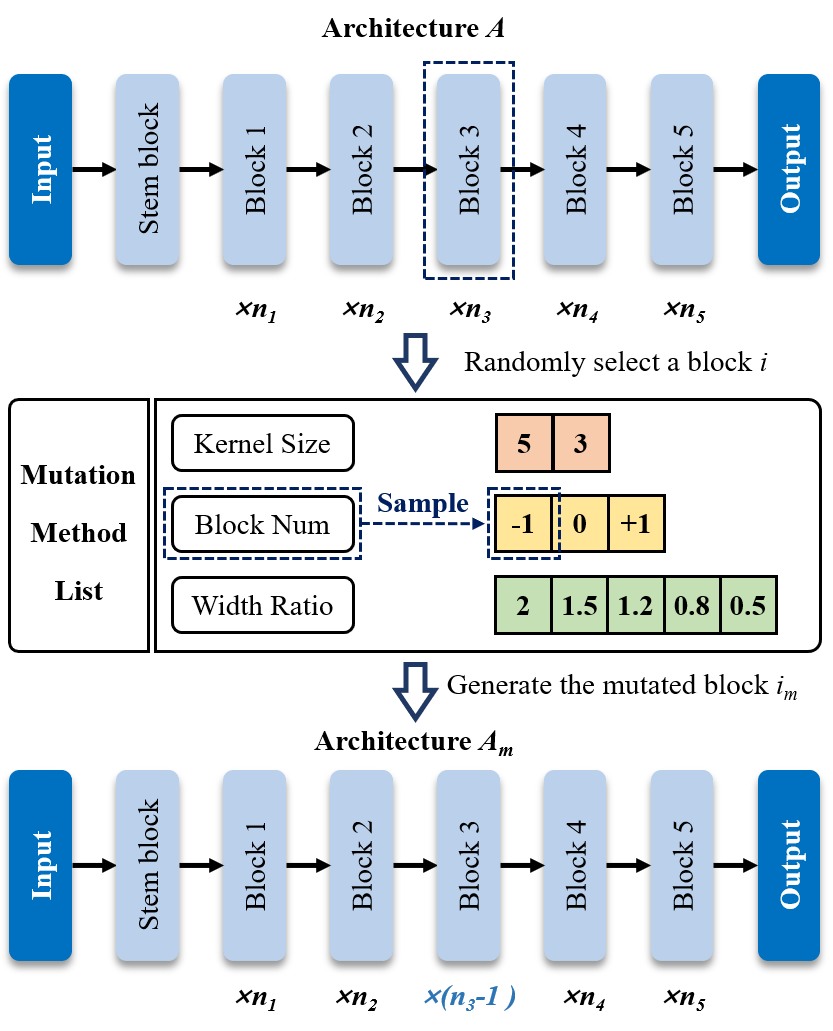}
        \caption{Visualization of the proposed TEC-NAS. We mutate the selected block by sampling an option and its corresponding choice in the mutation method list, such as kernel size, block number, and width radio.}
	\label{Search Algorithm}
\end{figure}

To search for the optimal detection backbones, we construct an efficient NAS framework called TEC-NAS as illustrated in Algorithm~\ref{algorithm}, based on the customized evolutionary algorithms. The population size $P$ is set to $K$, and the first architecture is derived from the initial setting. For each iteration, an architecture $F$ is randomly selected for mutation to generate offspring. During the mutation process, we first randomly select a block $i$ from the selected $F$. Then we mutate the block $i$ by sampling an option and its corresponding choice in the mutation method list, as shown in Fig.~\ref{Search Algorithm}. After mutation, the generated architectures $F_m$ that satisfy the computational budgets are updated into the population in descending order of score. The population size is kept constant by discarding individuals with lower scores. Moreover, we employ a coarse-to-fine strategy to refine the search process. Specifically, we divide the mutation process into two phases: a coarse phase before $T/2$ iterations, where we mutate the topology search space (block types and kernel size) and size search space (the number of layers and channels), and a refinement phase after $T/2$ iterations is used to only refine the size search space.
To satisfy the computational constraints of various deployment devices, we perform searches by imposing limits on computational budgets ($e.g.$ FLOPs, Layers, Params). After the specified iterations, TEC-NAS returns the highest-ranked backbone found during the search according to the aggregated proxy score. Its detection accuracy and resource requirements are subsequently assessed through downstream experiments.

\begin{algorithm}[!t]
    \caption{TEC-NAS} \label{algorithm}
    \KwIn{Search space $S$, computational budget $B$, total number of NAS iterations $T$, evolutionary population size $K$, coarse-to-fine flag $Flag$.}
    \KwOut{optimal backbone $A_o$.}
        Initialize the empty history sets for population $P$ and score sets $S^E$, $S^T$, and $S^C$.\\
        Initialize the first architecture $A_1$ for evolutionary search, $Flag$ = $False$.\\
        \While{$t=1 \ \KwTo \ T$}
            {   \If {$t \geq T/2$}
                    {$Flag = True$.}
                Randomly select $A_t$.\\
                Generate new individual by MUTATE($A_t$,$S$,$Flag$).\\
                \If {$A_t$ do not exceed the budget}
                {
                Compute the proxy scores of $s^e$, $s^t$ and $s^c$ of the architecture $A_t$.\\
                Append the scores $s^e$, $s^t$ and $s^c$ and the architecture $A_t$ to the corresponding history sets $S^e$, $S^t$, $S^c$ and $P$, respectively.\\
                Compute the final score of the $A_t$ in $P$ by non-linear aggregation with its corresponding ranking in $S^e$, $S^t$ and $S^c$.\\
                Append the $A_t$ to $P$ by descending sort.
                }
            Keep $K$ individuals in $P$ and remove networks with lower score.
            }
        Select the architecture $A_o$ with the highest score in $P$.
\end{algorithm}

\begin{algorithm}[!t]
    \caption{MUTATE} \label{algorithm1}
    \KwIn{Architecture $A_t$, search space $S$, coarse-to-fine flag $Flag$.}
    \KwOut{Randomly mutated architecture $A_m$.}
        Uniformly select a block $i$ in $A_t$.\\ 
       \eIf {$Flag == True$}
            {Uniformly alternate the topology and size search space.}
            {Uniformly alternate the size search space.}
        Return the mutated architecture $A_m$
\end{algorithm}

\section{Experiments}
\label{sec:experiments}
In this section, we first describe the cross-view fault detection datasets for freight trains and provide implementation details. Next, we compare TEC-NAS with the state-of-the-art (SOTA) methods. Finally, we present an ablation study and a discussion on experimental results.

\subsection{Datasets}
\begin{figure*}[!t]
    \centering
    \includegraphics[width=5in]{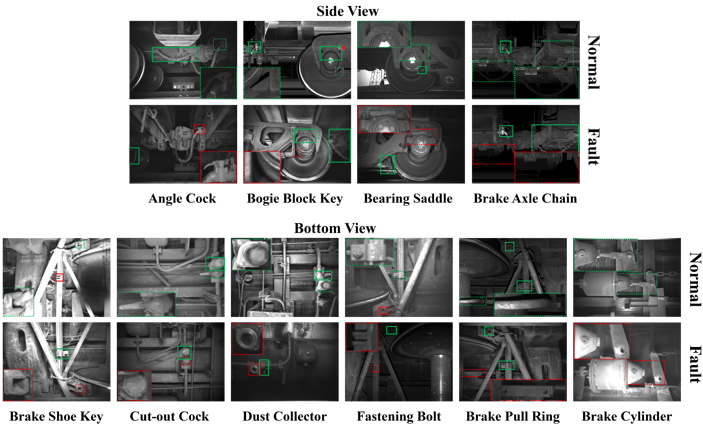}
    \caption{Side View and Bottom View datasets. The green box and red box represent the normal states and fault states of train components, respectively. The name of the parts corresponds to the content of the dotted box in the images above it. The top row images denote the normal states for its corresponding component (dotted box), while the bottom row is for fault states.} 
	\label{dataset}
\end{figure*}

\begin{figure}[!t]
	\centering	\includegraphics[width=3.5in]{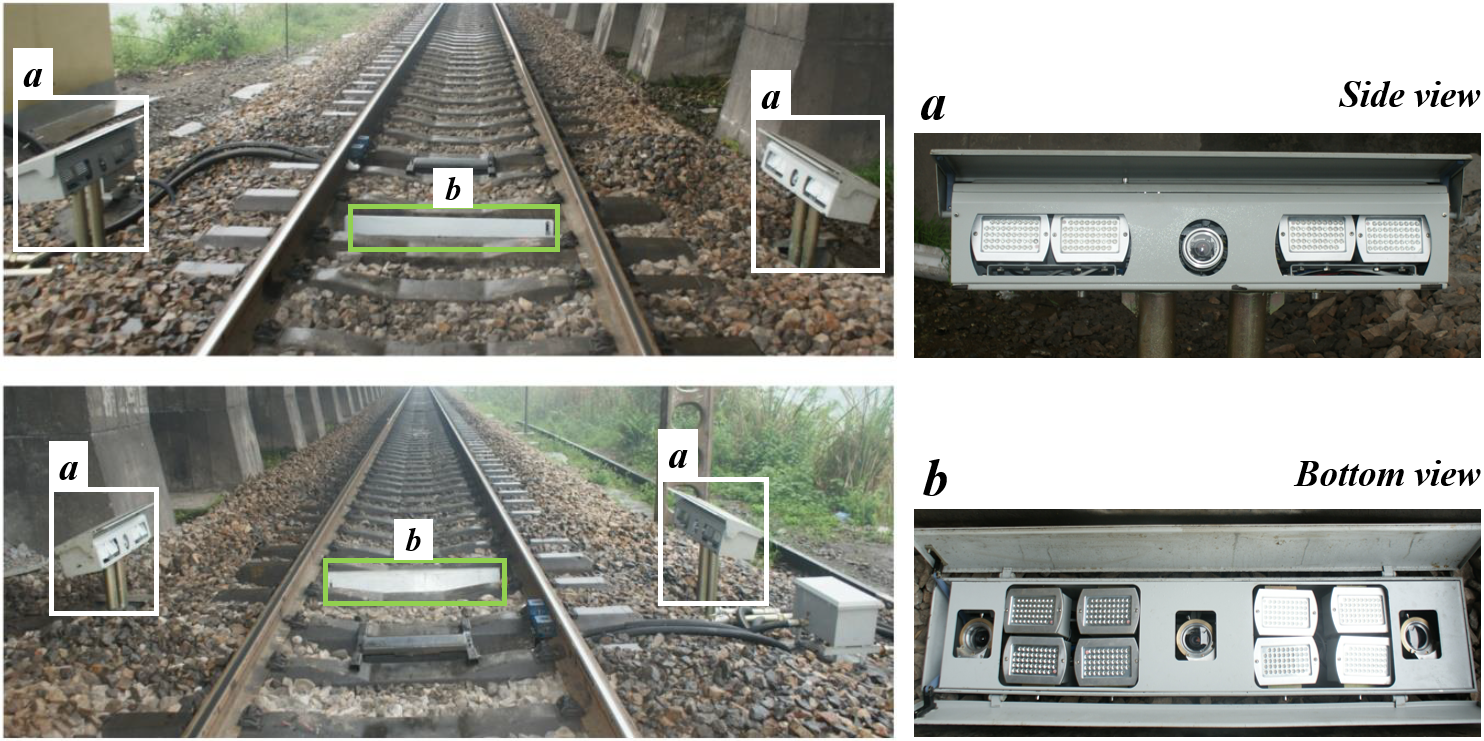}
        \caption{Image acquirement in the wild. (a) Side view. (b) Bottom view. }
	\label{hardware}
\end{figure}

To evaluate the effectiveness of our proposed method, we construct cross-view fault detection of freight train datasets consisting of 10 mechanical components, as shown in Fig.~\ref{dataset}. All images with a resolution of 700 $\times$ 512 are captured by the trouble of the moving freight car detection system (TFDS)~\cite{RFDNet}, where the high-speed linear array cameras are installed along and beside the railway, as shown in Fig.~\ref{hardware}. These components are closely related to the braking system of freight trains, which is vital for the safety of the railway transportation system. More details are as follows:
\begin{itemize}
\item  \textbf{Angle Cock} ensure the air connectivity between trains, which is crucial to the air brake system
of freight trains.
\item  \textbf{Brake Axle Chain} is a device that makes brake shoes press the wheel tread by manual operation to adjust speed or stop freight trains.
\item  \textbf{Bogie Block Key} is the key component on the bogie, which keeps the wheelset and the bogie from separating when the train derails.
\item  \textbf{Brake Cylinder} amplifies the compressed air thrust to the brake shoe to prevent the wheel from braking.
\item  \textbf{Brake Pull Ring}  breaks the brake valve stem to open up the access between the train tube and the atmosphere to generate emergency braking when the train derails.
\item  \textbf{Brake Shoe Key} guarantees the normal operation of the braking system and is positioned on the brake shoe.
\item  \textbf{Cut-out Cock} controls the operation of the air brake by controlling the airline of the bogie.
\item  \textbf{Dust Collector} uses centrifugal dust and gravity dust removal to prevent impurities from entering the air brake system and affecting the braking performance.
\item  \textbf{Fastening Bolt-on Brake Beam} plays an important role in ensuring the stability of the brake beam.
\end{itemize}
Our cross-view datasets contain two scenarios~\cite{zhang2024efficient}: Side View and Bottom View. More details are shown in Table~\ref{datasets}. To improve reproducibility and facilitate independent verification, we have publicly released the source code of TEC-NAS, the Side View and Bottom View freight-train datasets used in our experiments, and the trained model weights of the best-performing architecture. All these resources are available at \url{https://github.com/MVME-HBUT/TEC-NAS}.

\begin{table}[!t]
\renewcommand{\arraystretch}{1.5}
	\caption{Cross-view fault detection datasets of the freight trains.
		\label{datasets}}
	\centering
		\small
		\setlength{\tabcolsep}{3mm}{
		\begin{tabular}{lccc}
		\toprule
		\multirow{2}{*}{Dataset} &
            \multirow{2}{*}{Category} &
            \multicolumn{2}{c}{Total Instances} \\
            \cmidrule{3-4}
            & & train & val \\
            \midrule
            \multirow{7}{*}{Side View} &Angle Cock &1759 &804 \\
            & Brake Axle Chain &2398 &1058 \\
            & Bogie Block Key  &5391 &3064 \\
            & Brake Pull Ring &101 &62 \\
            & Brake Shoe Key  &486 &205 \\
            & Dust Collector  &33 &23 \\
            & Load-bearing Saddle  &5389 &3063 \\
            \midrule
            \midrule
            \multirow{8}{*}{Bottom View} 
            & Angle Cock &25 &13 \\
            & Brake Axle Chain &151 &71 \\
            & Brake Cylinder &1103 &476 \\
            & Brake Pull Ring &2140 &998 \\
            & Brake Shoe Key  &6601 &3542 \\
            & Cut-out Cock &1047 &822 \\
            & Dust Collector  &1090 &824 \\
            & Fastening Bolt &6536 &3516 \\
                \bottomrule
	\end{tabular}}
\end{table}

\subsection{Implementation Details}
This section presents the implementation details of the proposed framework. We describe the evaluation metrics, searching phase, and training phase, respectively.
\subsubsection{Evaluation Metrics}
For evaluation, we adopt average precision (AP) over multiple intersection over union (IoU) thresholds from 0.5 to 0.95 in steps of 0.05 as an evaluation metric, \textit{i.e.}, mean average precision (mAP), AP$_{50}$, AP$_{75}$. We also utilize average recall (AR) to measure the correct predictions concerning the ground truth. Apart from the precision evaluation, we also consider several hardware-related metrics, such as FLOPs, model size, and memory footprint, to evaluate the hardware efficiency of models.

\subsubsection{Searching Phase}
During the search process, the number of iterations $T$ is set to 20000 with a population $P$ of 128. We measure the proxy scores using random Gaussian inputs with a batch size of 32 and a resolution of 480 $\times$ 480. The searched efficient backbone is constructed with $n = 4$ blocks (except the stem block). We search for optimal networks under various computational budgets, including FLOPs, params, and block numbers. During the mutation process, we search for $\{-1,0,+1\}$ for the block numbers of the selected block and $\{0.5,0.8,1.2,1.5,2\}$ for the width of the selected block. The kernel size is mutated in set $\{3,5\}$. All the experiments are conducted on a single NVIDIA GTX3090Ti GPU.

\begin{table}[!t]
\renewcommand{\arraystretch}{1.5}
\centering
\caption{The detailed architecture of the custom TEC-NAS-S model.}
\footnotesize 
\setlength{\tabcolsep}{0mm}{
\begin{tabular}{cllccc}
\toprule
\textbf{No.} & \textbf{L/S} & \textbf{Operation (Kernel \& Blocks)} & \textbf{IC} & \textbf{OC} & \textbf{Stride} \\ \midrule
\textbf{Backbone:}  & & & & \\
0 & Stem & Conv3x3 + BN + ReLU & 3 & 32 & 2 \\
1 & Stage 1 & SuperRes (L=3, btn=80, K=3) & 32 & 256 & 2 \\
2 & Stage 2 & SuperRes (L=5, btn=192, K=3) & 256 & 512 & 2 \\
3 & Stage 3 & SuperRes (L=5, btn=152, K=3) & 512 & 768 & 2 \\
4 & Stage 4 & SuperRes (L=3, btn=352, K=3) & 768 & 1024 & 2 \\ \midrule
\textbf{Neck:}  & & & & \\
5 & Lateral1-4 & 1$\times$1 Conv (Projection) & [256, 1024] & 192 & 1 \\
6 & Top-Down & UpSample \& Element-wise Add & 192 & 192 & - \\
7 & Convs & P6, P7 Generation (Conv3x3) & 192 & 192 & 2 \\ \midrule
\textbf{Head:}  & & & & \\
8 & Tower & Stacked Conv3x3 (4 layers) & 192 & 192 & 1 \\
9 & Cls Head & Quality Focal Loss Branch & 192 & $N_{class}$ & 1 \\
10 & Reg Head & DFL Branch ($reg\_max=16$) & 192 & 68 & 1 \\
11 & Stat Head & DGIL (Statistical Information) & 192 & 1 & 1 \\ \bottomrule
\end{tabular}}
\label{table:architecture}
\end{table}

\subsubsection{Training Phase}
After the search process, we adopt the GFLV2~\cite{GFLv2} decoder together with the searched backbone for training from scratch. We conduct all experiments using a single NVIDIA GTX3090Ti GPU with a batch size of 12. The image size is maintained at 700 $\times$ 512. We adopt a 4$\times$ training strategy and use an SGD optimizer with 0.9 momentum and 0.0001 weight decay. We set the initial learning rate at 0.001 and use a linear learning rate decay schedule.

\subsection{Ablation Study}
\subsubsection{Searching architectures for fault detection}
To mitigate potential concerns regarding the computational overhead of navigating such a large search space, we provide a detailed analysis of the search efficiency based on the macro-topology specified in Table~\ref{table:architecture}. Crucially, unlike traditional training-based NAS methods that require partial or full network training for thousands of candidate architectures, TEC-NAS is a training-free framework. The evaluation of each candidate architecture relies entirely on zero-cost proxies (i.e., trainability, expressivity, and complexity), which require only a single forward and backward propagation using one batch of data without any weight optimization. Our domain-specific search space is highly optimized by restricting the evolutionary exploration strictly to the sequential backbone stages while keeping the downstream neck and head decoupled and fixed. This structural bounding guarantees that the cost of evaluating a single network configuration is minimal. The evolutionary algorithm efficiently evaluates a large population over thousands of iterations, bypassing expensive epoch-wise training. The whole search process can be completed within just a few GPU hours on a single workstation, making it suitable for real-world industrial deployment.

\subsubsection{Different Configurations of the Search Algorithm}
To investigate the impact of various training-free metrics and aggregation techniques, we perform several searches using various combinations and ranking aggregation methods. For all experiments, we use the same search and training strategy and subsequently evaluate the searched architecture on the Side View dataset. From Table~\ref{Configurations}, the combination of expressivity $s^E$ and trainability score $s^T$ achieves a better trade-off between accuracy and complexity over their single proxies. Similarly, the combination of complexity score $s^C$ and $s^T$ also provides an improved balance. This $s^T$ correlates with gradient propagation, prioritizing networks with fewer parameters to speed up convergence. As a result, it complements both $s^E$ and $s^C$ for effectively leveraging complementary features among the proxies. Moreover, the integration of $s^E$ and $s^C$ performs worse than the two combinations mentioned above since it overlooks the network's ability to converge. By integrating these three proxies non-linearly, we achieve competitive performance over other search configurations, outperforming the combination of $s^C$ and $s^T$ by 0.8\% AP$_{50}$ with fewer model sizes. In contrast, the linear aggregation method is worse than the non-linear one by 0.6\% mAP despite having an advantage in terms of model size. These observations indicate that the proposed nonlinear aggregation achieved favorable detection performance under the evaluated search configuration. However, they do not establish that Pareto-based approaches generally fail or that the aggregated rankings eliminate stochastic variability or guarantee an optimal architecture.

\begin{table}[!t]
	\renewcommand{\arraystretch}{1.5}
	\caption{Ablation study for different configurations of the search algorithm on the Side View dataset. We use linear (L) and non-linear (NL) aggregation (AG) methods to combine different metrics for comparison. M.S. refers to model size.}
	\label{Configurations}
 	\centering
	\setlength{\tabcolsep}{2pt}{
		\small
		\setlength{\tabcolsep}{2mm}{
		\begin{tabular}{cccccccc}
			\toprule
		  \multirow{1}{*}{$S^E$} &
            \multirow{1}{*}{$S^T$}& 
		\multirow{1}{*}{$S^C$}& 
        \multirow{1}{*}{AG}&
		\multirow{1}{*}{mAP}&
            \multirow{1}{*}{AP$_{50}$}&
		\multirow{1}{*}{AP$_{75}$} &
        \multirow{1}{*}{M.S. (MB)}
            \\
			\midrule
          \checkmark  & & & - &58.4 &87.4 &60.1 &193 \\
            &\checkmark & & - &59.1 &87.7 &61.3 & 85 \\
          & &\checkmark & - &59.2 &88.1 &62.7 &213 \\
          \midrule
          \checkmark  &\checkmark & & NL &58.7 &88.0 &61.0 &152 \\
          \checkmark  & &\checkmark & NL &59.1 &87.9 &62.8 &231 \\
          &\checkmark &\checkmark & NL &59.2 &88.2 &61.5 &213 \\
          \checkmark  &\checkmark &\checkmark & NL &59.5 &89.0 &62.7  &134\\ 
          \checkmark  &\checkmark &\checkmark & L &58.9 &87.9 &63.1 &101 \\
			\bottomrule
	\end{tabular}}}
\end{table}

\begin{table}[!t]
	\renewcommand{\arraystretch}{1.5}
	\caption{Performance comparison of different training-free metrics on the Side View dataset with GFLV2. FLOPs and Params are counted for the backbone on 480$\times$480 input.}
	\label{metrics}
 	\centering
	\setlength{\tabcolsep}{2pt}{
		\small
		\setlength{\tabcolsep}{1.3mm}{
		\begin{tabular}{lcccccc}
			\toprule
		  \multirow{2}{*}{Metric} &
		\multirow{2}{*}{mAP}&
            \multirow{2}{*}{AP$_{50}$}&
		\multirow{2}{*}{AP$_{75}$}&
        \multirow{2}{*}{\makecell[c]{FLOPs\\(G)}}& 
		\multirow{2}{*}{\makecell[c]{Params\\(M)}}& 
        \multirow{2}{*}{Layers}
            \\
            & & & & & &
            \\
            \midrule
        Synflow~\cite{Synflow} &56.8 &86.3 &60.2 &14.2 &7.5 &34 \\
        Logsynflow~\cite{Logsynflow} &59.1 &87.7 &61.3 &18.7 &5.9 &31 \\
        ZenNAS~\cite{Zennas} &58.4 &87.0 &60.3 &18.8 &23.8 &49 \\
        Entropy~\cite{Maedet} &58.4 &87.4 &60.1 &18.7 &18.9 &49  \\
        FLOPs~\cite{flops} &59.2 &88.1 &62.7 &18.9 &21.6 &34 \\
        Ours &59.5 &89.0 &62.7 &18.9 &11.8 &49 \\
			\bottomrule
	\end{tabular}}}
\end{table}

\subsubsection{Comparison with different training-free metrics for detection}
To evaluate the effectiveness of our proposed TEC-NAS, we compare TEC-NAS with different training-free methods such as Entropy~\cite{Maedet}, Synflow~\cite{Synflow}, ZenNAS~\cite{Zennas}, etc. All search processes are conducted under the same search space as ResNet-50 and hardware constraints (18.9 GFLOPS and 25.5M Params), after which we train searched backbones with GFLV2 head from scratch and test on the Side View dataset. The results are demonstrated in Table~\ref{metrics}. Our method outperforms the other five proxies on the side view dataset. Among these methods, synflow and logsynflow, as trainability metrics, have fewer FLOPs, Params, and Layers. This observation makes sense, as networks with smaller FLOPs, Params, and Layers have lower computational complexity, which can accelerate convergence. Conversely, expressivity and complexity metrics prefer higher complexity networks. However, ZenNAS and Entropy perform worse than Logsynflow, which demonstrates that networks with more parameters do not always exhibit better performance. Our method considers expressivity, trainability, and complexity comprehensively, thereby achieving high performance with moderate parameters.

\subsubsection{Correlation between Zero-Cost Indicators and Detection Performance}
To investigate whether the adopted zero-cost indicators provide useful signals for candidate screening, we conduct a rank-correlation analysis using 15 representative architectures from the NSGA-II candidate pool. All candidates belong to the same ResNet50-like search space, are evaluated using identical implementations of Entropy, LogSynFlow, and FLOPs, and are trained for 12 epochs under the same protocol on the Side View dataset. The TEC-NAS aggregated score is computed offline solely for this analysis and is not used during the NSGA-II search. Since the short-training stage selects architectures according to the best validation performance obtained within the 12 epochs, we calculate Kendall's $\tau_b$ and Spearman's $\rho$ between each indicator and the corresponding best validation mAP, as summarized in Table~\ref{tab:proxy_correlation}. Entropy achieves $\tau_b=0.488$ and $\rho=0.598$, both statistically significant, whereas LogSynFlow and $-\mathrm{FLOPs}$ show weaker and non-significant correlations. The aggregated score obtains $\tau_b=0.488$ and the highest Spearman correlation of $\rho=0.636$, indicating the strongest monotonic ranking consistency under the adopted screening criterion, although its Kendall correlation is equal to that of Entropy. The negative correlation of $-\mathrm{FLOPs}$ reflects the accuracy--efficiency trade-off in this candidate subset, since computational complexity is introduced primarily as a deployment constraint rather than as a direct accuracy predictor. These results suggest that no individual proxy deterministically predicts short-training detection performance, while coordinating complementary architectural properties provides a useful candidate-ranking signal. Nevertheless, because the analysis is based on 15 Pareto candidates and 12-epoch validation results rather than a large uniformly sampled benchmark or fully converged performance for all candidates, it should be interpreted as task-specific screening evidence rather than a universal correlation benchmark.

To further evaluate the ranking behavior of the proposed zero-cost evaluation strategy, we extend the correlation analysis to the complete NAS-Bench-201 search space, covering 15,625 architectures across CIFAR-10, CIFAR-100, and ImageNet16-120. Entropy and LogSynFlow are adapted to the NAS-Bench-201 architecture structure, and the nonlinear aggregated score is computed according to Eq.~(6). Kendall's $\tau_b$ and Spearman's $\rho$ are calculated against the corresponding 200-epoch validation accuracy. As shown in Table~\ref{tab:nb201_correlation}, Entropy and LogSynFlow exhibit consistently positive correlations across all three datasets, with Kendall's $\tau_b$ ranging from 0.5638 to 0.5955, demonstrating their effectiveness in capturing useful architecture-ranking information. The nonlinear aggregated score also maintains positive correlations, achieving $\tau_b$ values of 0.2771, 0.2886, and 0.3165 on CIFAR-10, CIFAR-100, and ImageNet16-120, respectively. Although its correlations with classification accuracy are lower than those of the individual indicators, TEC-NAS is designed for efficient backbone architecture search in freight-train object detection rather than classification accuracy prediction. Its aggregation strategy jointly considers expressivity, trainability, and computational complexity to support architecture evaluation under resource constraints. The slight improvement on ImageNet16-120 indicates nonlinear fusion is more promising when proxy signals are more diverse. Therefore, the NAS-Bench-201 results provide supplementary evidence of the ranking behavior of the adopted zero-cost indicators, while the effectiveness of the complete TEC-NAS framework is primarily evaluated through downstream freight-train fault detection performance and computational efficiency.

\begin{table}[!t]
\centering
\renewcommand{\arraystretch}{1.2}
\caption{Rank correlation between zero-cost indicators and the best validation mAP during the screening stage on the Side View dataset.}
\label{tab:proxy_correlation}
\setlength{\tabcolsep}{1pt}
\begin{tabular}{lcccc}
\toprule
Indicator & Kendall's $\tau_b$ & $p$-value
& Spearman's $\rho$ & $p$-value \\
\midrule
Entropy & \textbf{0.488} & \textbf{0.013}
& 0.598 & 0.019 \\
LogSynFlow & 0.293 & 0.135
& 0.411 & 0.128 \\
$-\mathrm{FLOPs}$ & -0.312 & 0.111
& -0.427 & 0.112 \\
Aggregated score & \textbf{0.488} & \textbf{0.013}
& \textbf{0.636} & \textbf{0.011} \\
\bottomrule
\end{tabular}
\end{table}

\begin{table}[!t]
\centering
\renewcommand{\arraystretch}{1.1}
\caption{Rank correlations of zero-cost indicators
and TEC-NAS aggregation with 200-epoch validation
accuracy on NAS-Bench-201 classification benchmarks
(15,625 architectures per dataset).}

\label{tab:nb201_correlation}
\setlength{\tabcolsep}{3pt}

\resizebox{\columnwidth}{!}{%
\begin{tabular}{lcccccc}
\toprule
& \multicolumn{2}{c}{CIFAR-10}
& \multicolumn{2}{c}{CIFAR-100}
& \multicolumn{2}{c}{ImageNet16-120} \\
\cmidrule(lr){2-3}
\cmidrule(lr){4-5}
\cmidrule(lr){6-7}

Indicator
& $\tau_b$ & $\rho$
& $\tau_b$ & $\rho$
& $\tau_b$ & $\rho$ \\
\midrule

Entropy
& 0.5658 & 0.7601
& 0.5955 & 0.7868
& 0.5698 & 0.7554 \\

LogSynFlow
& 0.5643 & 0.7628
& 0.5943 & 0.7870
& 0.5638 & 0.7534 \\

$-\mathrm{FLOPs}$
& -0.5341 & -0.7119
& -0.5489 & -0.7253
& -0.5072 & -0.6790 \\

\textbf{Aggregated score}
& 0.2771 & 0.4028
& 0.2886 & 0.4157
& 0.3165 & 0.4530 \\

\bottomrule
\end{tabular}%
}
\end{table}

\subsubsection{Comparison with NSGA-II}
To further evaluate the effectiveness of the proposed search strategy, we implement NSGA-II as a representative multi-objective evolutionary baseline that independently optimizes expressivity, trainability, and computational complexity without using the ranking-calibrated aggregation strategy adopted by TEC-NAS. For a fair comparison, both methods are evaluated on the Side View dataset using the same ResNet50-like search space, architecture evaluation budget, parameter and FLOP constraints, and downstream training protocol. As shown in Table~\ref{tab:nsga2_comparison}, NSGA-II achieves 54.8\% mAP, 82.2\% AP$_{50}$, and 57.4\% AP$_{75}$, whereas TEC-NAS obtains 59.5\% mAP, 89.0\% AP$_{50}$, and 62.7\% AP$_{75}$, corresponding to improvements of 4.7, 6.8, and 5.3\%, respectively. These results show that, under the matched ResNet50-like search setting, TEC-NAS identifies an architecture with higher downstream fault-detection accuracy than the selected NSGA-II solution. This comparison focuses on detection accuracy and should not be interpreted as strict dominance in the accuracy--complexity trade-off.

\subsubsection{Analysis of Intrinsic Architectural Properties}
To further examine the architectural trade-offs reflected by different zero-cost indicators, we evaluate the final backbone architectures selected by TPC-NAS~\cite{tpcnas}, YOLO-NAS~\cite{yolonas}, and TEC-NAS using three additional proxies under the same evaluation protocol, as shown in Table~\ref{tab:proxy_scores}. This is a post-hoc comparison of the resulting architectures, rather than a comparison of search procedures using these proxies as optimization criteria. NASWOT~\cite{NASWOT} and ZenNAS~\cite{Zennas} assess different aspects of proxy-based expressivity, for which higher values are generally preferred, whereas a lower logarithmic NTK condition number~\cite{NTK} indicates more favorable optimization conditioning. The results reveal distinct architectural trade-offs: TPC-NAS obtains the highest NASWOT and ZenNAS scores but the largest NTK condition number, while YOLO-NAS has the smallest NTK condition number but the lowest NASWOT score. TEC-NAS ranks second in NASWOT and the NTK condition number, although it achieves the lowest ZenNAS score. Nevertheless, as reported in Table~\ref{sota}, TEC-NAS achieves 58.8\% and 60.4\% mAP on the Bottom View and Side View datasets, respectively, compared with 43.9\% and 60.3\% for TPC-NAS and 49.4\% and 50.2\% for YOLO-NAS. This contrast shows that, among these selected backbones, a stronger score on an individual diagnostic proxy does not necessarily correspond to better task-specific detection performance. Thus, Table~\ref{tab:proxy_scores} demonstrates the divergent preferences and limitations of individual proxies and advocates a multi-property perspective for architecture evaluation, rather than asserting that TEC-NAS dominates all proxies.
TEC-NAS accordingly combines Entropy, LogSynFlow, and FLOPs in its actual search, while the effectiveness of that search strategy is examined separately through the correlation and controlled-search experiments.

\begin{table}[!t]
    \renewcommand{\arraystretch}{1.5}
    \caption{Comparison with NSGA-II on the Side View dataset under the same ResNet50-like search space, search budget, computational constraints, and downstream training protocol.}
    \label{tab:nsga2_comparison}
    \centering
    \setlength{\tabcolsep}{8pt}
    \begin{tabular}{lccc}
        \toprule
        Search Method & mAP & AP$_{50}$ & AP$_{75}$ \\
        \midrule
        NSGA-II & 54.8 & 82.2 & 57.4 \\
        TEC-NAS (Ours) & \textbf{59.5} & \textbf{89.0} & \textbf{62.7} \\
        \bottomrule
    \end{tabular}
\end{table}

\begin{table}[!t]
    \renewcommand{\arraystretch}{1.5}
    \caption{Post-hoc comparison of the final backbone architectures selected by different NAS methods using three zero-shot proxies. Higher NASWOT and ZenNAS scores and a lower NTK condition number are preferred under their respective definitions. The metrics characterize the selected architectures rather than the search procedures.}
    \label{tab:proxy_scores}
    \centering
    \small
    \setlength{\tabcolsep}{2mm}
    \begin{tabular}{lccc}
        \toprule
        Selected Backbone & NASWOT$\uparrow$ & ZenNAS$\uparrow$ & NTK ($\log_{10}$)$\downarrow$ \\
        \midrule
        TPC-NAS~\cite{tpcnas} & 1.3783 & 164.5270 & 1.7455 \\
        YOLO-NAS~\cite{yolonas} & 0.6896 & 156.5773 & 0.7492 \\
        TEC-NAS (Ours) & 1.3340 & 111.7722 & 1.1295 \\
        \bottomrule
    \end{tabular}
\end{table}

\subsubsection{Evaluation with Recent Zero-Cost Proxies}

To further evaluate the searched backbones using recent training-free NAS metrics, we additionally report MeCo and ZiCo in Table~\ref{tab:zico_meco}. These metrics are used only for supplementary evaluation and are not incorporated into the TEC-NAS aggregation function. Because both metrics aggregate layer-wise statistics, their raw magnitudes are affected by the number of contributing backbone layers. We therefore retain the original scores as the primary results and additionally report layer-normalized values as diagnostic indicators of architectural-depth effects. The results reveal noticeably different proxy preferences: TPC-NAS obtains the highest raw and layer-normalized MeCo scores, whereas YOLO-NAS achieves the highest accumulated ZiCo score. In contrast, TEC-NAS obtains the highest ZiCo-per-layer value and the best downstream detection accuracy, reaching 60.4\% mAP and 89.6\% AP$_{50}$. This discrepancy indicates that a large accumulated zero-cost score may partly reflect architectural depth and does not necessarily identify the most effective backbone for freight-train fault detection. The ZiCo result of TPC-NAS should be interpreted with particular caution, since only 19 of its 84 backbone convolutional layers exhibited sufficient cross-batch gradient variation to contribute valid terms to the accumulated score. Moreover, because ZiCo directly depends on gradients and each framework uses its native detection loss, the absolute ZiCo values should be interpreted as cross-framework references rather than strictly loss-controlled measurements. Overall, these results suggest that individual proxy values should be interpreted together with architectural depth, numerical validity, and downstream accuracy, supporting the motivation of TEC-NAS to search for a balanced architecture rather than maximizing a single zero-cost metric.

To address the limitations of post-hoc proxy evaluations, we further conducted independent architecture searches using MeCo and ZiCo as the search criteria, rather than merely computing their scores on previously selected architectures. The additional baselines adopted the ResNet50-like search space, a search budget of 20,000 iterations, a population size of 128, and identical architectural constraints. MeCo-NAS performed data-independent search, whereas ZiCo-NAS conducted dataset-specific searches using gradient-based statistics from fixed training mini-batches without updating model weights. The resulting backbones were integrated into GFLV2 and trained from scratch for 48 epochs. As shown in Table~\ref{tab:independent_proxy_search}, on the Side View dataset, TEC-NAS achieved 59.5\% mAP, exceeding MeCo-NAS (58.2\%) and ZiCo-NAS (58.9\%). On the Bottom View dataset, TEC-NAS achieved 58.8\% mAP, compared with 57.6\% for MeCo-NAS and 56.5\% for ZiCo-NAS, corresponding to improvements of 1.2 and 2.3 percentage points, respectively. These additional experiments extend the evaluation beyond post-hoc proxy comparisons and demonstrate the competitive downstream detection performance of TEC-NAS across both viewing scenarios.

\begin{table*}[!t]
    \renewcommand{\arraystretch}{1.4}
    \caption{Supplementary evaluation using MeCo and ZiCo. Raw scores follow the original metric definitions, while layer-normalized scores are provided to account for differences in backbone depth.}
    \label{tab:zico_meco}
    \centering
    \small
    \setlength{\tabcolsep}{1.5mm}
    \begin{tabular}{lcccccc}
        \toprule
        Model
        & mAP$\uparrow$ 
        & AP$_{50}$$\uparrow$
        & MeCo$\uparrow$
        & MeCo/Layer$\uparrow$
        & ZiCo$\uparrow$
        & ZiCo/Layer$\uparrow$ \\
        \midrule
        TPC-NAS~\cite{tpcnas}
        & 60.3 
        & 88.1
        & \textbf{0.6222}
        & \textbf{0.0074}
        & 92.4580$^{\dagger}$
        & 4.8662\\

        YOLO-NAS~\cite{yolonas}
        & 50.2
        & 80.3
        & 0.0654
        & 0.0009
        & \textbf{721.7681}
        & 10.0246\\

        TEC-NAS (Ours)
        & \textbf{60.4} 
        & \textbf{89.6}
        & 0.0738
        & 0.0014
        & 617.0244
        & \textbf{11.6420}\\
        \bottomrule
    \end{tabular}

    \vspace{1mm}
    \parbox{0.96\linewidth}{
        \footnotesize
        $^{\dagger}$Only 19 of the 84 TPC-NAS backbone layers contributed valid terms to its accumulated ZiCo score. Layer-normalized values are supplementary diagnostics rather than replacements for the original proxy definitions.
    }
\end{table*}

\begin{table}[t]
\centering
\small
\caption{Comparison of independent proxy-guided architecture
search methods on the Bottom View and Side View datasets.}
\label{tab:independent_proxy_search}
\renewcommand{\arraystretch}{1.2}
\setlength{\tabcolsep}{5pt}
\begin{tabular}{@{}l|ccc|ccc@{}}
\toprule
\multirow{2}{*}{\textbf{Model}} &
\multicolumn{3}{c|}{\textbf{Bottom View}} &
\multicolumn{3}{c}{\textbf{Side View}} \\
\cline{2-7}
& \textbf{mAP}
& \textbf{AP$_{50}$}
& \textbf{AP$_{75}$}
& \textbf{mAP}
& \textbf{AP$_{50}$}
& \textbf{AP$_{75}$} \\
\midrule

MeCo-NAS
& 57.6 & 90.1 & 63.8
& 58.2 & 87.6 & 60.0 \\

ZiCo-NAS
& 56.5 & 89.4 & 62.5
& 58.9 & 87.8 & 61.8 \\

\textbf{TEC-NAS (Ours)}
& \textbf{58.8}
& \textbf{91.4}
& \textbf{65.9}
& \textbf{59.5}
& \textbf{89.0}
& \textbf{62.7} \\
\bottomrule
\end{tabular}
\end{table}

\subsubsection{Architectural Generality and Efficiency Trade-Off}

To examine the accuracy--efficiency trade-offs of TEC-NAS across different CNN backbone families, we search across ResNet~\cite{resnet-50}, GhostNetV1~\cite{ghostnetv1}, and MobileNetV2~\cite{2018MobileNetV2} spaces under matched FLOPs budgets for each corresponding baseline comparison, as shown in Table~\ref{Search Space}. In the standard-scale regime, TEC-NAS-S achieves the same mAP as ResNet-18 (58.2\%) with fewer parameters (5.5M vs. 11.7M), although its AP$_{75}$ and average recall are lower. TEC-NAS-M improves mAP from 57.8\% to 59.5\% compared with ResNet-50 while reducing the parameter count from 25.5M to 11.8M. In the lightweight category, TEC-NAS-N improves AP$_{50}$ from 66.2\% to 89.6\% compared with GhostNetV1 while reducing the parameter count from 5.2M to 0.5M. As indicated in Table~\ref{Search Space}, TEC-NAS-N excludes SE blocks, and the present comparison does not isolate the effect of their removal on convergence. TEC-NAS-T improves AP$_{50}$ from 86.5\% to 88.3\% relative to MobileNetV2, with fewer parameters (1.3M vs. 3.5M). Overall, these results suggest that the training-free TEC-NAS framework can identify parameter-efficient CNN backbones with competitive or improved detection performance under the evaluated settings. However, the observed advantages depend on the backbone family and evaluation metric; they do not establish an absence of accuracy trade-offs across all metrics or a directly measured search-time speedup over weight-sharing NAS methods.

\begin{table}[!t]
	\renewcommand{\arraystretch}{1.5}
	\caption{Ablation on different search spaces. All experiments are trained with GFLV2 from scratch on the Side View dataset. $\ddag$ denotes that our search space does not include SE block compared with the original GhostNetV1.}
	\label{Search Space}
 	\centering
	\setlength{\tabcolsep}{2pt}{
		\small
		\setlength{\tabcolsep}{0.8mm}{
		\begin{tabular}{lccccccc}
			\toprule
		\multirow{2}{*}{Backbone} &
        \multirow{2}{*}{mAP}& 
		\multirow{2}{*}{AP$_{50}$}&  
        \multirow{2}{*}{AP$_{75}$}& 
        \multirow{2}{*}{AR$_{1}$}&
        \multirow{2}{*}{AR$_{10}$}&
\multirow{2}{*}{\makecell[c]{FLOPs\\(G)}}& 
		\multirow{2}{*}{\makecell[c]{Params\\(M)}}
            \\
            & & & & & & &
            \\
			\midrule
		  ResNet-18~\cite{resnet-50} &58.2 &86.9 &62.6 &64.7 &67.9 &8.4 &11.7 \\
            TEC-NAS-S  &58.2 &88.7 &60.4 &63.7 &66.1 &8.4 &5.5 \\
            \midrule
		  ResNet-50~\cite{resnet-50} &57.8 &87.1 &61.6 &64.1 &67.4 &18.9 &25.5 \\
            TEC-NAS-M  &59.5 &89.0 &62.7 &64.5 &67.0 &18.9 &11.8 \\
            \midrule
            GhostNetV1~\cite{ghostnetv1} &41.2 &66.2 &42.8 &50.9 &55.9 &0.7 &5.2 \\
            TEC-NAS-N$^{\ddag}$   &60.4 &89.6 &63.0 &65.9 &69.2 &0.7 &0.5 \\
            \midrule          
            MobileNetV2~\cite{2018MobileNetV2} &54.8 &86.5 &57.9 &61.2 &64.9 &1.5 &3.5 \\
            TEC-NAS-T   &59.0 &88.3 &60.9 &65.7 &69.1 &1.5 &1.3 \\
			\bottomrule
	\end{tabular}}}
\end{table}

\subsubsection{Adaptation on Different Detectors}
In Table~\ref{Adaptation}, we evaluate the adaptation of TEC-NAS using the one-stage detector GFLV2 and the set prediction detectors Sparse R-CNN~\cite{Sparse_R-CNN} and Deformable DETR.~\cite{Deformable_DETR} We exclude two-stage detectors with Region Proposal Networks (RPN) in the comparison, as they fail to converge without pretraining. This is mainly because RPN heavily relies on the quality of predefined anchors, which cannot be effectively improved without pretraining. For GFLV2, our method improves upon the baseline ResNet-50 by 1.7\% mAP and 1.9\% AP$_{50}$ while maintaining nearly half the model size. In terms of set prediction detectors, our method also demonstrates improvements in both accuracy and model size. TEC-NAS boosts mAP by 0.3\% and 0.4\% mAP, respectively, with Sparse R-CNN and Deformable DETR, compared to the ResNet-50. The proposed TEC-NAS dominates the baseline ResNet-50 on accuracy and computational efficiency with different detection frameworks, which demonstrates the adaptation of our method. 


\begin{table}[!t]
	\renewcommand{\arraystretch}{1.5}
	\caption{Comparison of different detectors with our method on the Side View dataset.}
	\label{Adaptation}
	\centering
	\small
	\setlength{\tabcolsep}{1mm}{
		\begin{tabular}{lccccc}
			\toprule
                \multirow{1}{*}{Method}& \multirow{1}{*}
            {Backbone}&
			\multirow{1}{*}
            {mAP}& 
			\multirow{1}{*}
            {AP$_{50}$}& 
			\multirow{1}{*}
            {AP$_{75}$}&
			\multirow{1}{*}
            {M.S. (MB)}\\
			\midrule
            \multirow{2}{*}{GFLV2~\cite{GFLv2}}
            &ResNet-50 &57.8 &87.1 &61.6 &246  \\
            &TEC-NAS-M &59.5 &89.0 &62.7 &128  \\
            \multirow{2}{*}{Sparse R-CNN~\cite{Sparse_R-CNN}}
            &ResNet-50 &56.6 &86.9 &59.7 &767  \\
            &TEC-NAS-M &57.4 &87.2 &60.1 &633  \\
            \multirow{2}{*}{Deform. DETR~\cite{Deformable_DETR}}
            &ResNet-50 &47.2 &83.1 &46.3 &475  \\
            &TEC-NAS-M &49.1 &83.5 &50.1 &315  \\
			\bottomrule
	\end{tabular}}
\end{table}

\begin{table*}
	\renewcommand{\arraystretch}{1.2}
	\caption{Comparison with the SOTA methods on the two typical fault datasets. All experiments are trained from scratch.}
		\label{sota}
	\centering
	\small
        \begin{threeparttable}
	\setlength{\tabcolsep}{1.0mm}{{
		\begin{tabular}{l|c|ccccc|ccccc|c|c}
			\Xhline{1pt}
			\multirow{3.2}{*}{Methods}& 
			\multirow{3.2}{*}{Backbone}&
                \multicolumn{10}{c|}{Datasets}&
                \multirow{3.2}{*}{\makecell[c]{Model Size\\(MB)}} &
                \multirow{3.2}{*}{\makecell[c]{Test Memory$^{*}$\\(MB)}}
                \\
                \cline{3-12}
                & &
                \multicolumn{5}{c|}{Bottom View}&
                \multicolumn{5}{c|}{Side View}&
                &  \\
                \cline{3-12}
                & & mAP &AP$_{50}$ &AP$_{75}$ &AR$_{1}$ & AR$_{10}$&
                    mAP &AP$_{50}$ &AP$_{75}$ &AR$_{1}$ & AR$_{10}$&
                &  \\
                \Xhline{0.5pt}
        FCOS	\cite{FCOS}	 &ResNet-50  
            &27.6 &49.4 &27.8 &42.4 &51.9 
            &22.4 &35.2 &23.4 &37.2 &42.0 
            &245 &2257
            \\
        GFLV2 \cite{GFOCAL} &ResNet-50 
            &57.1 &90.5 &63.8 &64.8 &67.7 
            &58.2 &87.4 &63.1 &63.8 &67.6 
            &246 & 2267
            \\
        RetinaNet \cite{Retinanet}  &ResNet-50 
            &32.2 &61.0 &29.7 &44.9 &51.8 
            &24.0 &41.7 &23.4 &36.2 &39.9 
            &280 &2303
            \\
        VarifocalNet \cite{VarifocalNet}   &ResNet-50 
            &56.3 &84.7 &61.6 &64.1 &68.1 
            &55.0 &82.9 &59.4 &63.2 &68.1 
            &250 &2317
            \\
        YOLOv13
            \cite{yolo13}   &CSPDarknet
            &59.0 &\textbf{91.0} &66.5 &65.9 &69.8 
            &57.1 &84.8 &60.8 &\textbf{65.0} &70.8 
            &\textbf{5} &4088
            \\
        YOLOX
            \cite{YOLOX}   &CSPDarknet
            &57.4 &85.8 &61.3 &59.8 &62.6 
            &\textbf{58.8} &\textbf{89.5} &\textbf{64.5} &62.6 &64.5 
            &119 &1783
            \\
        Faster R-CNN \cite{Faster_R-CNN}		&ResNet-50 
            &15.0 &32.0 &11.2 &26.2 &29.6 
            &15.4 &29.0 &15.4 &25.0 &29.0 
            &316 &2523
            \\
        Libra R-CNN 
            \cite{Libra_R-CNN}	&ResNet-50  
            &30.3 &59.2 &27.6 &42.2 &46.5
            &24.9 &45.1 &23.8 &33.6 &37.1 
            &318 &2503
            \\
        Sparse R-CNN	\cite{Sparse_R-CNN}	&ResNet-50 
            &55.2 &87.5 &61.3 &62.5 &64.7 
            &56.3 &86.1 &59.1 &63.9 &66.9 
            &767 &2133
            \\
        Cascade R-CNN	\cite{Cascade_R-CNN}	&ResNet-50 
            &15.5 &31.3 &12.5 &22.1 &24.8 
            &20.5 &34.2 &21.1 &28.0 &30.5 
            &528 &2665
            \\
        DETR \cite{DETR}	&ResNet-50 
            &23.7 &37.6 &23.7 &31.8 &48.7
            &22.8 &39.8 &22.5 &17.0 &18.1
            &485 &2007
            \\
        Deform. DETR \cite{Deformable_DETR}	&ResNet-50 
            &46.8 &88.5 &43.0 &55.0 &59.3
            &47.2 &83.1 &46.3 &56.6 &62.2
            &475 &2021
            \\ 
        
        DEIM \cite{deim}	&ResNet-50 
            &\textbf{60.0} &90.0 &\textbf{67.9} &\textbf{66.5} &\textbf{73.7}
            &57.7 &85.2 &63.0 &63.8 &\textbf{71.5}
            &532 &\textbf{1260}
            \\
            \hline
        OPANAS \cite{2021OPANAS}   &ResNet-50
            &30.4 &62.7 &25.2 &41.6 &46.2 
            &24.9 &46.7 &22.7 &34.2 &37.3 
            &272 &\textbf{1381}
            \\
        NAS-FPN \cite{NAS-FPN}  &ResNet-50
            &56.0 &\textbf{92.0} &62.7 &62.8 &64.8 
            &52.7 &86.8 &52.4 &60.6 &63.7 
            &520 &4393
            \\
        NAS-FCOS \cite{NAS-FCOS}   &Searched
            &53.6 &87.8 &57.8 &60.3 &64.9
            &50.6 &79.4 &53.2 &60.1 &64.9
            &293 &2395
            \\ 
        NAS FTI-FDet \cite{zhang2024efficient}   &Searched
            &41.6 &79.0 &37.4 &50.1 &51.0
            &59.9 &90.3 &64.2 &65.9 &68.0
            &88 &1625
            \\ 
        YOLO-NAS \cite{yolonas}   &Searched
            &49.4 &88.4 &40.1 &58.0 &61.5
            &50.2 &80.3 &45.6 &58.7 &61.7
            &256 &4676
            \\ 
        TPC-NAS \cite{tpcnas}   &Searched
            &43.9 &65.2 &50.6 &56.1 &60.7
            &60.3 &88.1 &\textbf{64.9} &\textbf{68.2} &\textbf{73.2}
            &\textbf{31} &2790
            \\             
        TEC-NAS (Ours)  &Searched 
            &\textbf{58.8} &91.4 &\textbf{65.9} &\textbf{65.9} &\textbf{68.7}
            &\textbf{60.4} &\textbf{89.6} &63.0 &65.9 &69.2
            &40 &2181
            \\ \Xhline{1pt}
\end{tabular}}}
        \begin{tablenotes}
            \footnotesize  
        \item[*] The test memory is evaluated on a single NVIDIA GTX3090Ti GPU using 1 image per batch.
      \end{tablenotes}
    \end{threeparttable}
\end{table*}

\subsection{Comparison with SOTA Methods}
To further evaluate the overall performance of TEC-NAS, we compare it with representative hand-crafted detectors, training-based NAS methods, and recent NAS-based detectors. These baselines cover one-stage, two-stage, transformer-based, and search-based paradigms, providing a broad comparison in terms of detection accuracy, model size, test-memory consumption, and cross-view performance. The experimental results are summarized in Table~\ref{sota}.

\subsubsection{Comparison with Hand-crafted Methods}
We first compare TEC-NAS with representative hand-crafted detectors, including one-stage, two-stage, and transformer-based methods. As shown in Table~\ref{sota}, TEC-NAS achieves a favorable balance between detection accuracy and model compactness across the two datasets. For example, compared with GFLV2~\cite{GFLv2}, TEC-NAS improves the mAP from 57.1\% to 58.8\% on the Bottom View dataset and from 58.2\% to 60.4\% on the Side View dataset, while reducing the model size from 246 MB to 40 MB. Compared with DEIM, TEC-NAS achieves slightly lower mAP on the Bottom View dataset (58.8\% vs. 60.0\%) but higher mAP on the Side View dataset (60.4\% vs. 57.7\%), with a substantially smaller model size of 40 MB compared with 532 MB. These results indicate that TEC-NAS remains competitive with strong manually designed detectors while providing a compact architecture suitable for resource-constrained railway inspection.

\subsubsection{Comparison with Training-based NAS Methods}
We further compare TEC-NAS with representative training-based NAS methods, including NAS-FPN~\cite{NAS-FPN}, NAS-FCOS~\cite{NAS-FCOS}, and OPANAS~\cite{2021OPANAS}. These techniques require computationally intensive architecture optimization or training-based evaluation, yet can yield competitive results on specific metrics. For example, NAS-FPN achieves a higher AP$_{50}$ on the Bottom View dataset, while OPANAS requires less test memory. Nevertheless, TEC-NAS achieves higher mAP on both datasets. In particular, compared with NAS-FPN, TEC-NAS improves mAP by 2.8\% on the Bottom View dataset and 7.7\% on the Side View dataset, while reducing the model size from 520 MB to 40 MB and test memory from 4393 MB to 2181 MB. These comparisons show that TEC-NAS provides a favorable balance between detection performance and model efficiency relative to representative training-based NAS approaches.

\subsubsection{Comparison with Recent NAS Methods}
We compare TEC-NAS with recent NAS-based detectors, including YOLO-NAS~\cite{yolonas}, TPC-NAS~\cite{tpcnas}, and NAS FTI-FDet~\cite{zhang2024efficient}. Among these methods, TEC-NAS achieves the highest mAP on both the Bottom View and Side View datasets, reaching 58.8\% and 60.4\%, respectively. Compared with YOLO-NAS, TEC-NAS improves mAP by 9.4\% on the Bottom View dataset and 10.2\% on the Side View dataset, while reducing the model size from 256 MB to 40 MB. Compared with NAS FTI-FDet, TEC-NAS reduces the model size from 88 MB to 40 MB and improves the Bottom View mAP from 41.6\% to 58.8\%, although NAS FTI-FDet requires less test memory. Compared with TPC-NAS, TEC-NAS achieves similar Side View performance (60.4\% vs. 60.3\%) but substantially higher Bottom View mAP (58.8\% vs. 43.9\%), indicating more consistent performance across the two trackside viewing conditions. Overall, TEC-NAS provides a competitive balance among detection accuracy, model compactness, and cross-view performance.

\begin{figure*}[!t]
	\centering	\includegraphics[width=6.3in]{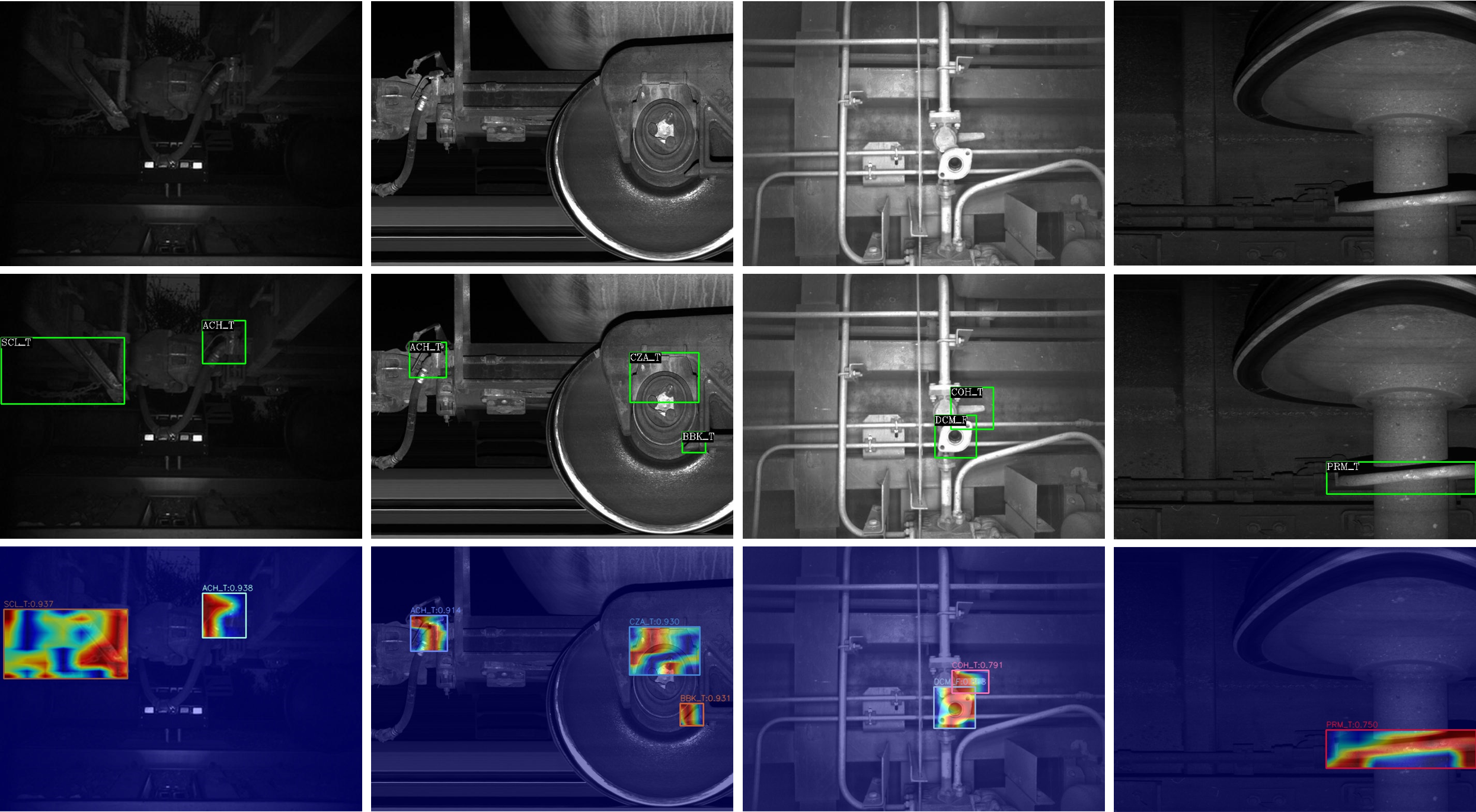}
        \caption{Visual results of our method through Grad-CAM~\cite{gradcam}. The top, middle, and bottom rows correspond to the original images, ground truth, and class response maps, respectively. Our method achieves precise localization and exhibits a strong response for all components in the class response maps.}
	\label{gradcam}
\end{figure*}

\subsection{Generalization on MS-COCO}
To further evaluate the generality and transferability of the proposed TEC-NAS framework beyond specialized industrial datasets, we conduct experiments on the large-scale MS COCO 2017 benchmark. Unlike the trackside fault-detection datasets, MS COCO contains diverse object categories, considerable scale variation, and complex real-world backgrounds, thereby providing a more challenging setting for evaluating the transferability of the searched architecture. As shown in Table~\ref{tab:coco_generalization}, all models use the same detection head and downstream training protocol for a fair comparison. Compared with the baseline architecture, TEC-NAS improves mAP from 20.6\% to 36.3\%, AP$_{50}$ from 30.6\% to 52.6\%, and AP$_{75}$ from 22.0\% to 39.2\%. Consistent improvements are also observed in AR$_1$ and AR$_{10}$. These results indicate that the architecture identified by TEC-NAS is not limited to the specialized trackside fault-detection domain and can transfer effectively to a large-scale general-purpose object-detection dataset.

\begin{table}[!t]
	\centering
	\renewcommand{\arraystretch}{1.5}
    \caption{Generalization performance of the baseline architecture and TEC-NAS on the MS COCO 2017 validation set. All models use the same detection head and downstream training protocol for a fair comparison.}
	\label{tab:coco_generalization}
	\small
	\setlength{\tabcolsep}{2.5mm}{
	\begin{tabular}{lccccc}
		\toprule
		\textbf{Method} & \textbf{mAP} & \textbf{AP$_{50}$} & \textbf{AP$_{75}$} & \textbf{AR$_{1}$} & \textbf{AR$_{10}$} \\
		\midrule
		Baseline & 20.6 & 30.6 & 22.0 & 22.4 & 35.1 \\
		\textbf{TEC-NAS (Ours)} & \textbf{36.3} & \textbf{52.6} & \textbf{39.2} & \textbf{31.4} & \textbf{51.0} \\
		\bottomrule
	\end{tabular}}
\end{table}

\subsection{Visualization and Discussion}
To provide qualitative insight into the detection behavior of the searched architecture, we employ Grad-CAM~\cite{gradcam} to visualize class-discriminative regions, as shown in Fig.~\ref{gradcam}. The response maps suggest that TEC-NAS attends to relevant component regions across examples exhibiting variations in scale and shape. These visualizations complement the quantitative detection results but do not, on their own, establish precise localization or superior robustness. Our current search space and evaluation primarily focus on CNN-based backbones; whether the same proxy definitions and ranking strategy extend to Transformer or hybrid CNN--Transformer detectors remains to be investigated. Exploring these architectures and evaluating robustness under more diverse operating conditions are directions for future work.

From an architecture search perspective, Pareto-based optimization and rank aggregation address multiple objectives in different ways. Pareto dominance is not inherently sensitive to differences in the numerical scales of objectives, whereas direct scalarization without suitable normalization may be affected by such differences. Pareto-based methods may yield multiple non-dominated candidates, requiring an additional preference or selection rule when a single backbone is needed. The proposed TEC-NAS instead converts Entropy, LogSynFlow, and FLOPs into within-population rankings and combines them into a unified score for evolutionary selection. This formulation reduces dependence on raw proxy magnitudes and offers a practical way to integrate heterogeneous architectural indicators under explicit resource constraints. However, rank aggregation neither removes stochastic variability in zero-cost estimates nor guarantees an optimal trade-off or the highest downstream detection accuracy. We therefore assess its effectiveness through the controlled NSGA-II comparison, proxy correlation analysis, and downstream detection experiments, rather than treating these benefits as theoretical guarantees.

\section{Conclusion}
\label{sec:conclusion}

In this paper, we present TEC-NAS, a training-free neural architecture search framework optimized for visual fault detection in freight train systems. By jointly considering trainability, expressivity, and computational complexity through nonlinear rank-based aggregation, TEC-NAS provides a unified criterion for evaluating candidate architectures within a domain-informed, resource-constrained search space. This formulation reduces direct dependence on the numerical magnitudes of individual zero-cost proxies, while differences in proxy preferences and estimation variability may remain. Extensive experiments on freight-train images show that TEC-NAS achieves 58.8\% mAP and 60.4\% mAP on the Bottom View and Side View datasets, respectively, with competitive detection performance and compact backbone designs among the evaluated methods. These findings suggest that training-free, multi-property architecture evaluation may support the development of resource-efficient railway inspection models. However, improvements in operational inspection safety and reductions in maintenance expenditures were not directly evaluated and require further validation in real deployment settings. Future work will investigate the extension of TEC-NAS to Transformer and hybrid CNN--Transformer detectors, as well as the integration of rank-based evaluation into multi-objective evolutionary search and its effects on candidate selection and search efficiency.

\small
\bibliographystyle{elsarticle-num-names}
\bibliography{Ref.bib}

\end{document}